\RequirePackage[T1]{fontenc}
\documentclass[letterpaper, 10 pt, conference]{ieeeconf}

\IEEEoverridecommandlockouts

\title{\LARGE \bf
GeoBridge: Geo-Registration between Ground and Aerial Images via Generative View Bridging
}

\usepackage{latexml}
\iflatexml
\providecommand{\IEEEauthorblockN}[1]{\authorblockN{#1}}
\providecommand{\IEEEauthorblockA}[1]{\authorblockA{#1}}

\author{
\IEEEauthorblockN{Luo Wang}
\IEEEauthorblockA{\small ShanghaiTech University}
\and
\IEEEauthorblockN{Miaomiao Liu}
\IEEEauthorblockA{\small Australian National University}
\and
\IEEEauthorblockN{Jingyi Yu}
\IEEEauthorblockA{\small ShanghaiTech University}
\and
\IEEEauthorblockN{Yujiao Shi\textsuperscript{\textdagger}}
\IEEEauthorblockA{\small ShanghaiTech University\\
\textsuperscript{\textdagger}Corresponding author}
}

\else
\author{Luo Wang$^{1}$, Miaomiao Liu$^{2}$, Jingyi Yu$^{1}$, Yujiao Shi$^{1,\dagger}$\\[2pt]
{\small $^{1}$ShanghaiTech University\qquad $^{2}$Australian National University}\thanks{$^{\dagger}$Corresponding author}}
\fi

\usepackage{graphicx}
\usepackage{amssymb}
\usepackage{booktabs}
\usepackage{cite}
\usepackage{xcolor}
\usepackage{amsmath}
\DeclareMathOperator*{\argmax}{arg\,max}

\begin{document}

\maketitle
\thispagestyle{empty}
\pagestyle{empty}

\begin{abstract}

Estimating camera poses across aerial and ground viewpoints is a fundamental
problem for robot localization and mapping in large-scale environments, where globally referenced aerial imagery and robot-centric ground observations provide complementary views of the same scene.
Existing localization and registration methods often fail in this setting due to the extreme discrepancies in viewpoint, scale, appearance, and field-of-view between aerial and ground imagery. In this paper, we present GeoBridge, a framework that bridges the aerial-and-ground domain gap through geometry-consistent virtual view synthesis. Instead of directly matching aerial and ground images, GeoBridge first reconstructs a globally consistent aerial scene and synthesizes ground-level virtual views that inherit accurate world-scale geometry. This formulation converts the challenging cross-view matching problem into a more tractable same-view registration task.
To achieve robust localization in large-scale urban environments, we further introduce a hierarchical multi-stage retrieval pipeline that progressively filters candidate virtual views through feature retrieval, correspondence verification, and spatial consistency checking. We then lift dense correspondences between real and virtual views into 3D and recover a global similarity transformation through robust geometric alignment.
Extensive experiments on both synthetic and real-world datasets demonstrate that GeoBridge consistently outperforms state-of-the-art image-based localization, structure-based localization, and 3D registration methods, providing accurate alignment between robot-centric ground observations and globally referenced aerial reconstructions.

\end{abstract}

\begin{figure*}[t]
    \centering
    \includegraphics[width=0.9\linewidth]{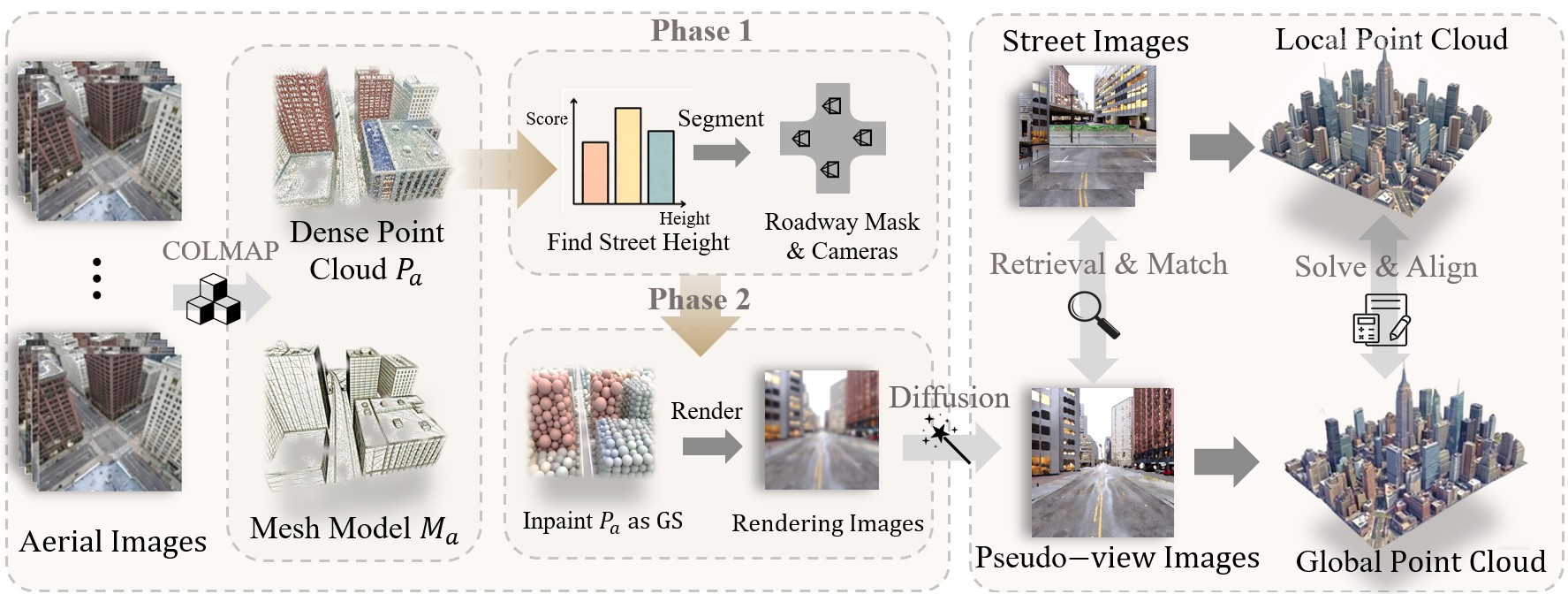}
    \caption{
    Overview of the proposed GeoBridge framework for aerial-to-ground pose estimation. Given aerial images, we first reconstruct a dense aerial point cloud using COLMAP and estimate roadway regions for strategic virtual camera placement. Ground-level virtual views are then rendered from the aerial reconstruction and refined using a diffusion model to reduce appearance discrepancies. By retrieving and matching real ground images with synthesized virtual views, we establish reliable cross-domain correspondences and align the local ground reconstruction with the global aerial coordinate system through robust similarity registration.
    }
    \label{fig:intro}
\end{figure*}

\section{Introduction}

Aerial and ground cameras provide complementary observations of large-scale environments. Aerial imagery offers globally referenced, wide-area coverage and consistent scene geometry, while ground-level imagery captures detailed structures and appearances from perspectives closer to those encountered by mobile robots. Establishing a common geometric frame between these heterogeneous observations is important for robotic perception and mapping in large-scale urban environments.
In particular, an aerial reconstruction can serve as a globally consistent spatial reference, while a robot's ground observations or local reconstruction can be geo-registered to this reference for downstream mapping, localization, and navigation.

Despite substantial progress in visual localization and 3D reconstruction~\cite{schonberger2016structure, schonberger2016pixelwise, sarlin2020superglue, leroy2024grounding, wang2025vggt, wang2025pi}, accurately geo-registering aerial and ground observations remains challenging,
particularly when a robot operates in an environment for which a globally referenced aerial reconstruction is available but no direct aerial-to-ground correspondence can be reliably established.
For image-based methods, the large viewpoint discrepancy leads to substantial differences in scale, appearance, and field of view, making direct cross-view matching unreliable. For 3D registration methods, the main challenge lies in the limited and asymmetric visibility between aerial and ground observations: the two reconstructions often have insufficient spatial overlap, different scene coverage, and inconsistent point densities. Moreover, ground reconstructions from Structure-from-Motion are defined up to an unknown similarity transformation, making direct alignment sensitive to initialization and reconstruction noise. These challenges limit the robustness of existing methods for globalizing robot-centric observations in large-scale urban environments.

In this paper, we introduce GeoBridge, a framework for geo-registering ground observations to a globally consistent aerial reconstruction through geometry-consistent virtual view synthesis. Rather than directly matching aerial and ground images, GeoBridge generates ground-level virtual views from the aerial reconstruction, transforming the challenging aerial-to-ground matching problem into a same-view real-to-virtual matching problem. As illustrated in Fig.~\ref{fig:intro}, we first reconstruct a dense aerial scene from UAV imagery and strategically place virtual cameras along roadway regions. The resulting ground-level views are rendered and refined with diffusion-based generative priors to improve their visual consistency with real ground observations. We then retrieve and match real ground images against the virtual views, establish reliable geometric correspondences, and estimate a global similarity transformation to align the local ground reconstruction with the aerial coordinate system.

To identify reliable matches from a large, initially unpaired set of virtual views, we develop a hierarchical multi-stage retrieval pipeline that progressively filters candidates through global feature retrieval, dense correspondence verification, and spatial consistency checking. The verified correspondences are lifted into 3D and jointly aggregated across multiple matched observations, enabling robust estimation of the global similarity transformation. This multi-view geometric aggregation improves registration stability under substantial viewpoint changes, occlusions, and partial correspondence failures.

Extensive experiments on synthetic and real-world urban datasets demonstrate that GeoBridge consistently improves geo-registration accuracy and robustness over representative image-based, structure-based, and 3D registration methods. The results further demonstrate strong generalization and stable performance across diverse scenes and challenging observation conditions. By aligning robot-centric ground observations with a globally referenced aerial reconstruction, GeoBridge provides a practical geometric foundation for large-scale robot localization and mapping.

Our contributions are summarized as follows:
(i) We propose GeoBridge, a synthesis-guided framework that establishes a common geometric bridge between aerial and ground observations, reformulating severe cross-view geo-registration as same-view matching through geometry-consistent virtual views.
(ii) We introduce a hierarchical correspondence discovery pipeline that progressively combines global retrieval, dense correspondence verification, and spatial consistency to identify reliable real-to-virtual matches from a large, unpaired image set.
(iii) We develop a robust multi-view geometric registration strategy that jointly aggregates 3D correspondences to recover a globally consistent similarity transformation between the ground reconstruction and the aerial coordinate system.

\section{Related Work}
\label{sec:related_work}

\textbf{Image-Based Pose Estimation \& Localization}
Image-based pose estimation has achieved strong performance in intra-view settings. Classical SfM/MVS pipelines, such as COLMAP \cite{schonberger2016structure, schonberger2016pixelwise}, combined with learned feature matching~\cite{sarlin2019coarse, sarlin2020superglue}, recover camera poses through explicit geometric alignment. More recently, feed-forward methods such as DUSt3R~\cite{wang2024dust3r}, MASt3R~\cite{leroy2024grounding}, VGGT~\cite{wang2025vggt}, and $\pi^3$~\cite{wang2025pi} directly infer camera poses from images. However, these methods rely on reliable cross-view correspondences, which become difficult to establish under large viewpoint, scale, and field-of-view differences, especially in aerial-to-ground urban scenes.

Ground-to-satellite localization further explores cross-view geo-localization through image retrieval or local refinement~\cite{shi2019spatial, shi2020looking, zhu2021vigor, ye2024cross, ye2025cross, shi2022beyond, fervers2023c, xia2023convolutional, song2023learning, wang2025bevsplat, xia2025fg}. For autonomous vehicle localization, SIBCL~\cite{wang2023satellite} uses measured 3D points to align ground and satellite features and iteratively refine the pose. Ground-to-satellite registration also anchors visual SLAM trajectories to reduce drift~\cite{zhang2024increasing}. Limited visual overlap remains challenging in cross-view localization. In contrast, GeoBridge reconstructs a 3D scene from aerial images and synthesizes geometry-consistent ground-level views, converting aerial-to-ground matching into same-view real-to-virtual matching.

\textbf{Structure-Based Image Pose Estimation}. Structure-based methods leverage explicit 3D representations, including point clouds, Gaussian Splatting (GS)~\cite{kerbl20233d}, and Neural Radiance Fields (NeRF)~\cite{mildenhall2021nerf}, to impose stronger geometric constraints. iNeRF~\cite{yen2021inerf} iteratively minimizes photometric residuals and depends on pose initialization. In contrast, 6DGS~\cite{matteo20246dgs} uses pixel--ray associations to solve poses in closed form without initialization. STDLoc~\cite{huang2025sparse} uses feature-aware view rendering and matching for localization. VioLA~\cite{chao2024viola} combines image inpainting and depth completion to support video-to-LiDAR registration, demonstrating the utility of scene completion for alignment. However, aerial-to-ground registration remains challenging due to occlusion, appearance and scale inconsistencies, and rendering artifacts.

\textbf{3D-to-3D Point Cloud Registration}. 3D registration methods, such as GeoTransformer and GaussReg~\cite{chang2024gaussreg, qin2023geotransformer}, align independently reconstructed 3D scenes by exploiting global structural correlations. Their ability to capture structures such as street contours and architectural layouts provides a more holistic alternative to local feature matching. However, aerial and ground reconstructions often differ substantially in spatial coverage, point density, and scale, which can degrade the generalization and robustness of pre-trained registration models~\cite{chang2024gaussreg, qin2023geotransformer}. GeoBridge instead establishes reliable image-to-image correspondences through geometry-consistent virtual views before performing multi-view 3D alignment.

\begin{figure*}[t]
    \centering
    \includegraphics[width=0.9\linewidth]{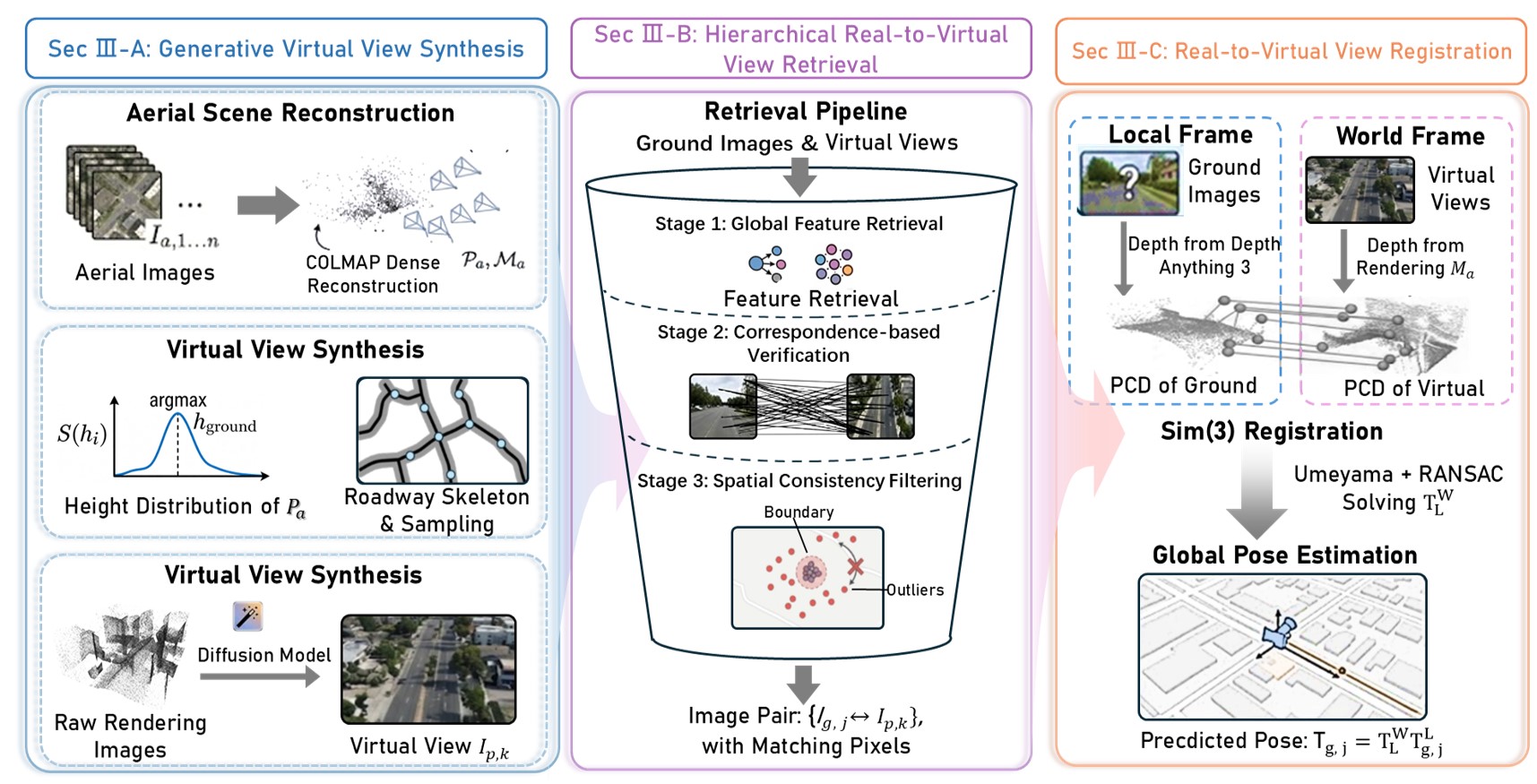}
    \caption{
    GeoBridge Overview. Our framework bridges the aerial-ground domain gap through three stages: (i) generating geometry-aware, refined virtual views from aerial data (Sec.~\ref{camera}); (ii) matching these with real images via a hierarchical retrieval pipeline (Sec.~\ref{retrieval}); and (iii) estimating a similarity transformation from 3D correspondences for real-to-virtual coordinate alignment (Sec.~\ref{estimation}).
    }
    \label{fig:framework}
\end{figure*}

\section{Method}
\label{sec:method}

We address the challenging task of aerial-to-ground pose estimation in large-scale urban environments. Formally, let $\mathcal{I}_a = \{I_{a,1}, I_{a,2}, \dots, I_{a,n} \}$ be a set of aerial images with known global poses $\mathcal{T}_a = \{\mathbf{T}_{a,1}, \mathbf{T}_{a,2}, \dots, \mathbf{T}_{a,n} \}$ defined in a world coordinate system $\mathcal{W}$. Given a set of ground images $\mathcal{I}_g = \{I_{g,1}, I_{g,2}, \dots, I_{g,m} \}$ captured within the same geographic region, our objective is to accurately estimate their corresponding global poses $\mathcal{T}_g = \{\mathbf{T}_{g,1}, \mathbf{T}_{g,2}, \dots, \mathbf{T}_{g,m} \}$ within $\mathcal{W}$.

To leverage the geometric consistency of the ground-level observations, we first employ a standard Structure-from-Motion (SfM) pipeline (e.g., COLMAP) to recover the relative poses $\mathcal{T}^L_g$ of the ground images within a local reference frame $\mathcal{L}$:
\begin{equation}
    \mathcal{T}^L_g = \{\mathbf{T}^L_{g,1}, \mathbf{T}^L_{g,2}, \dots, \mathbf{T}^L_{g,m} \} = \text{SfM}(\mathcal{I}_g)
\end{equation}
Consequently, the global pose estimation problem is reduced to solving for a similarity transformation $\mathbf{T}_L^W \in \text{Sim}(3)$ that aligns the local coordinate system $\mathcal{L}$ with the world coordinate system $\mathcal{W}$. The final global pose for each ground image is then recovered as $\mathbf{T}_{g,i} = \mathbf{T}_L^W \mathbf{T}^L_{g,i}$.

Aerial and ground images can depict the same scene at radically different scales and perspectives, making reliable correspondences difficult to establish~\cite{leroy2024grounding, lin2025depth, wang2025vggt, wang2025continuous, wang2024dust3r, wang2025pi}. With only a single image pair~\cite{vuong2025aerialmegadepth, yu2026aerial}, limited overlap or repetitive structures can leave these ambiguities unresolved. GeoBridge introduces ground-level virtual views as an intermediary: matching real and virtual ground views reduces the viewpoint gap, while aggregating multiple pairs provides geometric constraints beyond an individual match.

Our pipeline has three stages (Fig.~\ref{fig:framework}). First, COLMAP reconstructs an aerial point cloud $\mathcal{P}_a$ and mesh $\mathcal{M}_a$. We place virtual cameras along roadways, render ground-level views, and refine them with a pretrained diffusion model to improve appearance consistency (Sec.~\ref{camera}). Second, hierarchical retrieval identifies co-visible candidates through global similarity, dense correspondence verification, and spatial consistency (Sec.~\ref{retrieval}). Finally, we lift matches into 3D and aggregate them across observations to estimate $\mathbf{T}_L^W$, aligning the ground reconstruction with the aerial frame (Sec.~\ref{estimation}).

\subsection{Generative Virtual View Synthesis}
\label{camera}

To bridge the extreme domain gap between aerial and ground perspectives, we introduce synthesized ground-level virtual views as a geometric intermediary. A key requirement is to place virtual cameras such that they resemble real ground observations while remaining geometrically valid within the reconstructed scene.
We first reconstruct a dense aerial geometry using COLMAP, obtaining a point cloud $\mathcal{P}_a$ and mesh $\mathcal{M}_a$:
\begin{equation}
    \mathcal{P}_a, \mathcal{M}_a = \text{COLMAP}_\text{dense}(\{ I_{a,i}\}_{i=1}^{n}, \{{\bf T}_{a,i}\}_{i=1}^{n} ).
\end{equation}
We adopt COLMAP for its robustness and global consistency in large-scale environments, enabling reliable camera placement. In contrast, recent feed-forward reconstruction methods often suffer from pose drift, leading to geometrically inconsistent layouts. Given this reconstruction, we aim to place virtual cameras that satisfy four criteria: (i) located slightly above the ground plane, (ii) positioned within navigable regions (e.g., streets rather than building interiors), (iii) aligned with road structures, and (iv) covering diverse horizontal viewing directions.

\textbf{Ground Region Estimation.}
Instead of relying on image-based segmentation~\cite{kirillov2023segment, cuttano2026insid3}, which performs poorly on fragmented roadway regions, we exploit geometric cues from the multi-view aerial point cloud to identify spatially consistent ground regions.

We first leverage the gravity direction (derived from aerial poses or a gravity estimator~\cite{veicht2024geocalib}) and partition $\mathcal{P}_a$ into $H$ bins along this axis. For each height bin $h_i$, we define a score:
\begin{equation}
    S(h_i) = (1 - \operatorname{CDF}(h_i)) + \sum_{k=i-1}^{i+1} \operatorname{PDF}(h_k),
\end{equation}
where the $(1-\operatorname{CDF})$ term favors lower elevations, while the $\operatorname{PDF}$ prioritizes dense broad planar structures. This yields a robust estimate of the ground height as $h_{\text{ground}} = h_{i^\star}$, where $i^\star = \argmax_{1\le i\le H} S(h_i).$

\textbf{Skeleton-based Camera Sampling.}

After estimating $h_{\text{ground}}$, we project nearby points onto the $XZ$ plane and apply density thresholding to obtain a ground mask. Rather than uniform sampling, we perform skeletonization~\cite{niu2025skeleton, widyaningrum2019skeleton} to extract 1D road centerlines, which better capture navigable paths and reduce occlusion.
We then uniformly sample points along the skeleton and place virtual cameras slightly above the ground ($\approx 3$ meters). At each location, we instantiate $K$ cameras with uniformly distributed horizontal orientations. This design mimics real ground-level acquisition while ensuring broad coverage and minimizing invalid placements. As a result, the generated camera set concentrates on semantically meaningful regions and avoids geometric artifacts such as building interiors.

\textbf{Photorealistic Virtual View Synthesis.}
Given the virtual cameras, we render ground-level views from the dense aerial point cloud. To reduce holes and visibility artifacts in direct point rendering, we use a \emph{density-adaptive Gaussian rendering} scheme. Each point $\mathbf{p} \in \mathcal{P}_a$ is represented by a Gaussian sphere that inherits its position and color. These Gaussians are constructed directly from the point cloud and rendered without scene-specific optimization.
The radius $r$ is determined based on point density:
\begin{equation}
    r = \sqrt{\frac{k \cdot \text{Area}(\text{BBox}(\mathcal{P}_a))}{|\mathcal{P}_a| \cdot \pi}},
\end{equation}
where $|\mathcal{P}_a|$ is the number of points and $k$ is a scaling factor (set to 5). This formulation ensures sufficient surface coverage while avoiding excessive blurring, effectively reducing rendering holes.

Despite complete geometry, the rendered views often suffer from blurred textures and missing regions, hindering reliable matching. We therefore refine them with the diffusion-based inpainting model Difix3D+~\cite{wu2025difix3d+} to improve texture realism and recover missing content. The resulting virtual views $I_v = \{I_{v,1}, \ldots, I_{v,L}\}$ have known poses $T_v = \{T_{v,1}, \ldots, T_{v,L}\}$ in the aerial coordinate system; their geometric reference is provided by the mesh depths used in Sec.~\ref{estimation}. The aerial reconstruction and virtual views can be prepared once and reused for new ground-image sets within the same map.

\subsection{Hierarchical Real-to-Virtual View Retrieval}
\label{retrieval}

 Only a small subset of the generated virtual views overlaps with a given ground image. Exhaustive matching is expensive, while similar facades, vegetation, and street layouts can produce misleading matches. We therefore filter candidates with progressively stronger constraints: global similarity narrows the search, dense correspondences verify local agreement, and spatial consistency helps resolve ambiguities that remain in individual pairs. This yields a compact set of real--virtual pairs for registration.

\textbf{Stage-1: Global Feature Retrieval.}
We first perform efficient coarse retrieval to eliminate irrelevant virtual views. Specifically, we adopt Aggregated Selective Match Kernels (ASMK)~\cite{tolias2013aggregate}, following MASt3R-SfM~\cite{duisterhof2025mast3r}, to extract and cluster local features into visual words and retrieve virtual views based on feature co-occurrence and similarity. This stage reduces the search space from all virtual views to the top-$K$ candidates for each ground image while maintaining high recall.

\textbf{Stage-2: Correspondence-based Verification.}
To resolve ambiguities caused by visually similar but geometrically distinct regions, we further verify the top-$K$ candidates using dense correspondences. We leverage MASt3R~\cite{leroy2024grounding} to establish pixel-level matches between each ground image and its candidate virtual views. Candidate pairs are filtered according to the number of inlier correspondences and their aggregated confidence, removing false matches caused by repetitive structures and appearance similarities.

\textbf{Stage-3: Spatial Consistency Filtering.}
Finally, we enforce spatial consistency across the remaining candidate views to resolve ambiguities that cannot be determined from individual image pairs. Correct matches tend to cluster around the target region, whereas incorrect matches are spatially scattered. We therefore compute the spatial median of the candidate virtual camera poses and remove outliers based on their distance to this robust center. The resulting real--virtual pairs are both geometrically and spatially consistent, providing reliable inputs for subsequent multi-view pose estimation.

\subsection{Real-to-Virtual View Registration}
\label{estimation}
Given the high-confidence real--virtual pairs obtained in Sec.~\ref{retrieval}, we estimate a similarity transformation $\mathbf{T}_L^W \in \mathrm{Sim}(3)$ to align the local ground reconstruction with the global coordinate system of the virtual views. Although diffusion-based inpainting may introduce visual artifacts and multi-view inconsistencies, jointly aggregating dense correspondences across multiple image pairs suppresses outliers and improves geometric consistency. Specifically, MASt3R provides dense 2D correspondences between ground and virtual images. Denote the correspondences between $I_g$ and $I_v$ as $\mathcal{C} = \{(u_{g,k}, v_{g,k}) \leftrightarrow (u_{v,k}, v_{v,k})\}_{k=1}^{N}$. We then lift these correspondences into 3D in their respective coordinate systems.

For each ground image, we lift matches into the local frame $\mathcal{L}$ using depth $D_g$ predicted by DA3~\cite{lin2025depth} and relative camera poses $\mathbf{T}_g^L$ recovered by COLMAP:
\begin{equation}
{\bf p}_{g,k} = \mathbf{T}_{g,k}^L \cdot \left( D_g(u_{g,k}, v_{g,k}) \cdot K_g^{-1} [u_{g,k}, v_{g,k}, 1]^\top \right),
\end{equation}
where $K_g$ is the intrinsic matrix. Aggregating all points yields a local point set $\mathcal{P}_g$.

For the virtual image, depth $D_v$ is directly obtained from the rendered aerial mesh $\mathcal{M}_a$, which is defined in the global coordinate system $\mathcal{W}$. The corresponding 3D points are computed as:
\begin{equation}
{\bf p}_{v,k} = \mathbf{T}_{v,k} \cdot \left(D_v(u_{v,k}, v_{v,k}) \cdot K_v^{-1} [u_{v,k}, v_{v,k}, 1]^\top\right).
\end{equation}
This produces a point set $\mathcal{P}_v$ with absolute scale. Together, these steps establish cross-frame 3D correspondences $\{ \mathbf{p}_{g,k} \leftrightarrow \mathbf{p}_{v,k} \}_{k=1}^N$, linking the local and global coordinate systems.

Given the 3D correspondences, we estimate the similarity transformation $\mathbf{T}_L^W$ using a robust fitting procedure. Specifically, we combine RANSAC with the Umeyama algorithm~\cite{umeyama1991least} to handle outliers and obtain solution: $ \mathbf{T}_L^W = \text{RANSAC}(\text{Umeyama}(\mathcal{P}_g,\mathcal{P}_v))$.
This formulation jointly recovers rotation, translation and scale, enabling consistent alignment between different frames.
Finally, the global poses of all ground images are obtained by transforming their local poses $\mathbf{T}_{g,i} = \mathbf{T}_L^W \mathbf{T}_{g,i}^L$.

By performing registration in 3D space, our approach effectively mitigates residual appearance gaps and resolves scale ambiguity, resulting in stable and accurate cross-view pose estimation.

\section{Experiment}
\label{sec:experiment}

\textbf{Datasets.} We evaluate our method on the large-scale synthetic MatrixCity~\cite{li2023matrixcity} and real-world HorizonGS~\cite{jiang2025horizon} datasets.
MatrixCity provides photorealistic aerial and ground-view images with accurate geometry and camera poses. We use the \emph{Small-city} subset and divide it into ten non-overlapping $100\text{m} \times 100\text{m}$ subregions. Each subregion contains 64--85 aerial images and 158--234 ground images, with ground trajectories spanning approximately 15--23m.
HorizonGS contains two large-scale urban scenes, each covering approximately $200\text{m} \times 200\text{m}$. We divide each scene into four partially overlapping regions to simulate localized pose estimation. To reduce redundancy and non-uniform sampling, we downsample aerial and ground images using a $20\text{m} \times 20\text{m}$ spatial grid defined by the intersection of each camera ray with the ground.
Our method can also operate on full scenes without partitioning. The subdivision reflects practical deployment, where coarse pose priors (e.g., noisy GPS) can constrain the search space and improve efficiency and robustness.

\textbf{Evaluation Metrics.}
We evaluate predicted ground-camera poses against ground truth (GT). Following VGGT~\cite{wang2025vggt}, we report AUC@30 for relative camera pose estimation, combining relative rotation and relative translation-direction accuracy. Both relative pose errors are measured in degrees. We additionally report the Absolute Rotation Error (ARE) in degrees and the Absolute Trajectory Error (ATE) in meters. For each pose, the translation error is computed as $\|\mathbf{t}_{\mathrm{GT}}-\mathbf{t}_{\mathrm{est}}\|_2$.
To further evaluate robustness, we include the Pose Estimation Rate (PER), defined as the percentage of queries for which a valid pose is estimated, and Recall under varying accuracy thresholds.

\textbf{Implementation Details.}
We adopt the official pre-trained weights of MASt3R for dense correspondence estimation.
For virtual view generation, we sample 400 camera locations along the extracted ground skeleton. At each location, we place 8 virtual cameras with uniformly distributed horizontal orientations, covering the full $360^\circ$ field of view, resulting in a diverse set of candidate views.
Our default pipeline uses publicly available pretrained Difix3D+ weights without task-specific fine-tuning, to avoid specialization to synthetic training scenes. Fine-tuning Difix3D+ on MatrixCity improved synthetic-test accuracy but reduced real-world generalization, likely due to limited training diversity. We therefore use the original pretrained weights.
Our method does not require model training/fine-tuning and is directly evaluated on a single RTX 4090 GPU.

\subsection{Comparison with the State-of-the-Art}

\begin{table*}[t]
\centering
\setlength{\abovecaptionskip}{0pt}
\setlength{\belowcaptionskip}{0pt}
\caption{ Camera pose estimation results on Synthetic Data.
}
\label{tab:t1}
\resizebox{\textwidth}{!}{%
\begin{tabular}{lccccccc}
\toprule
Method &
AUC@30$\uparrow$ & ARE ($^\circ\!\downarrow$) & ATE ($m\!\downarrow$) & PER $\uparrow$ & Recall@5m/10$^\circ$ $\uparrow$ & Recall@10m/20$^\circ$ $\uparrow$ & Runtime  $\downarrow$\\
\midrule
COLMAP \cite{schonberger2016structure}      & 0.018 & 96.85 & 385.83 & 44.01\% & 0.00\% & 0.00\% & 16min 57s \\
MASt3R \cite{leroy2024grounding}  & 0.052 & 68.23 & 505.55 & 74.65\% & 0.00\% & 0.00\% & 6h 27min 3s \\
CUT3R \cite{wang2025continuous}   & 0.000 & 161.29 & 3804.81 & \textbf{100.00\%} & 0.00\% & 0.00\% & 1min 47s\\
VGGT \cite{wang2025vggt}    & 0.055 & 57.77 & 146.13 & \textbf{100.00\%} & 0.00\% & 0.00\% & 25min 23s \\
$\pi^3$ \cite{wang2025pi}   & 0.000 & 139.06 & 328.17 & \textbf{100.00\%} & 0.00\% & 0.00\% & 2min 56s \\
Depth Anything 3 \cite{lin2025depth}   & 0.023 & 73.03 & 753.24 & \textbf{100.00\%} & 0.00\% & 0.00\% & 2min 0s \\
\midrule
STDLoc \cite{huang2025sparse}  & 0.001 & 128.66 & 546.30 & 93.31\% & 0.00\% & 0.00\% & 3h 34min 27s \\
\midrule
GeoTransformer \cite{qin2023geotransformer}   & 0.415 & 2.88 & 16.76 & \textbf{100.00\%} & 36.97\% & 74.65\% & 41min 33s \\
GaussReg \cite{chang2024gaussreg}  & 0.251 & 7.88 & 42.91 & \textbf{100.00\%} & 46.48\% & 77.82\% & 17min 25s\\
\midrule
Ours   & \textbf{0.811} & \textbf{1.59} & \textbf{5.58} & \textbf{100.00\%} & \textbf{53.85\%} & \textbf{81.90\%} & 1h 25min 12s
\\
\bottomrule
\end{tabular}%
}
\end{table*}

\begin{table*}[t]
\centering
\setlength{\abovecaptionskip}{0pt}
\setlength{\belowcaptionskip}{0pt}
\caption{Camera pose estimation results on Real Data.
}
\label{tab:t2}
\resizebox{0.85\textwidth}{!}{
\begin{tabular}{lcccccc}
\toprule
Method &
AUC@30$\uparrow$ & ARE ($^\circ\!\downarrow$) & ATE ($m\!\downarrow$) & PER $\uparrow$ & Recall@5m/10$^\circ$ $\uparrow$ & Recall@10m/20$^\circ$ $\uparrow$ \\
\midrule
COLMAP \cite{schonberger2016structure}      & 0.000 & - & - & 0.00\% & 0.00\% & 0.00\% \\
MASt3R \cite{leroy2024grounding}  & 0.024 & 72.99 & 172.65 & \textbf{100.00\%} & 0.00\% & 0.00\% \\
CUT3R \cite{wang2025continuous}   & 0.019 & 106.76 & 200.78 & \textbf{100.00\%} & 0.00\% & 0.00\% \\
VGGT \cite{wang2025vggt}    & 0.162 & 65.84 & 48.89 & \textbf{100.00\%} & 0.00\% & 1.95\% \\
$\pi^3$ \cite{wang2025pi}  & 0.000 & 136.41 & 91.00 & 26.34\% & 0.00\% & 0.00\% \\
Depth Anything 3 \cite{lin2025depth}   & 0.204 & 23.19 & 54.60 & \textbf{100.00\%} & 0.00\% & 0.00\% \\
\midrule
STDLoc \cite{huang2025sparse}  & 0.000 & 127.05 & 1996350.72 & \textbf{100.00\%} & 0.00\% & 0.00\% \\
\midrule
GeoTransformer \cite{qin2023geotransformer}   & 0.074 & 103.10 & 82.64 & \textbf{100.00\%} & 0.00\% & 15.29\%  \\
GaussReg \cite{chang2024gaussreg} & 0.000 & 83.02 & 57.28 & \textbf{100.00\%} & 0.00\% & 0.00\%  \\
\midrule
Ours  & \textbf{0.717} & \textbf{8.88} & \textbf{2.82}  & \textbf{100.00\%} & \textbf{93.87\%} & \textbf{100.00\%}  \\
\bottomrule
\end{tabular}%
}
\end{table*}

\begin{figure*}[t]
    \centering
    \includegraphics[width=0.8\linewidth]{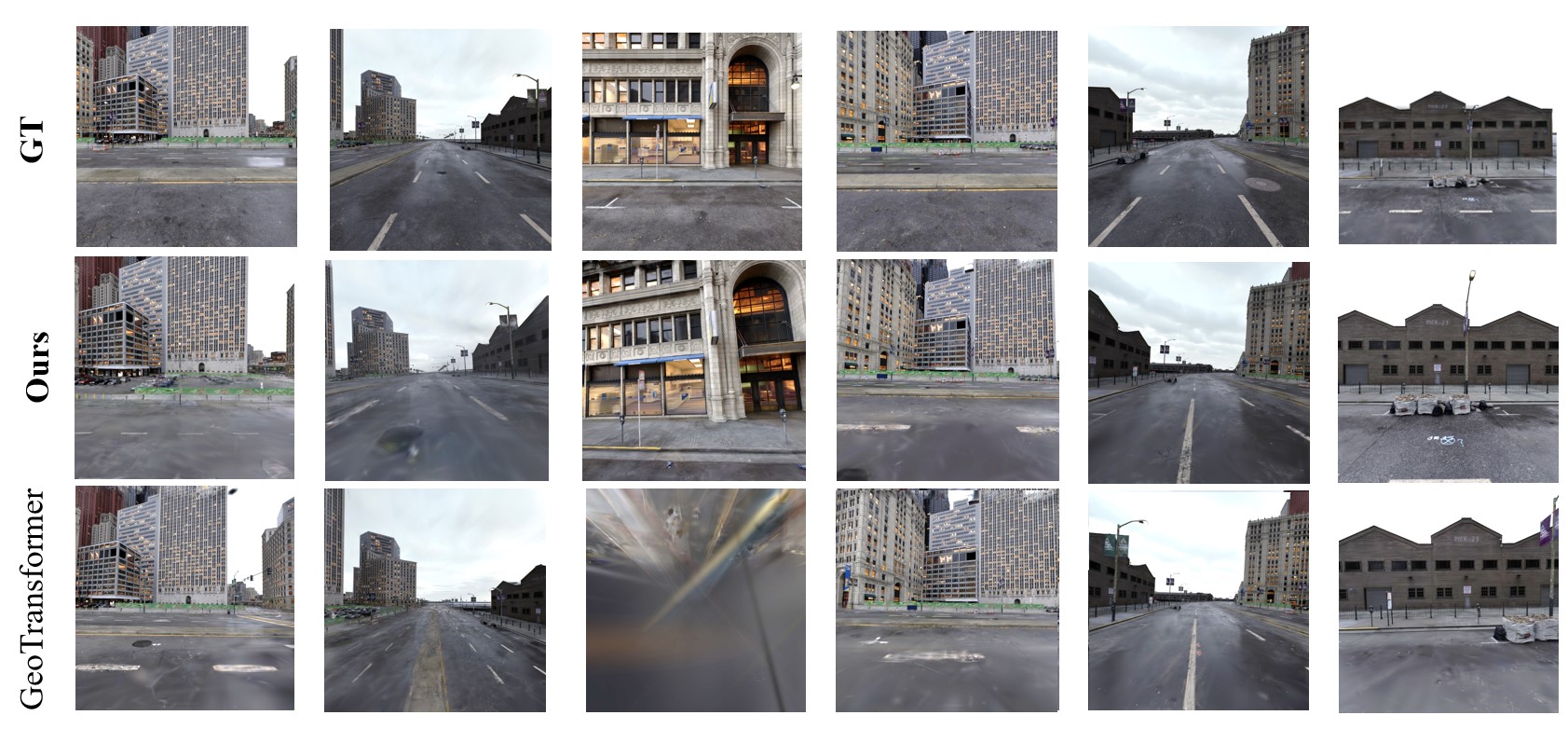}
    \caption{
    Qualitative comparison on MatrixCity.
    Using scenes reconstructed with the HorizonGS algorithm, we render the predicted ground-camera poses and compare them with ground-truth (GT) observations.
    From top to bottom: GT, GeoBridge (Ours), and GeoTransformer. GeoBridge demonstrates superior pose accuracy, yielding renderings with closer alignment to the GT observations. }
    \label{fig:visual}
\end{figure*}

We compare GeoBridge against representative approaches from three categories:
(i) {image-based pose estimation}, including COLMAP~\cite{schonberger2016structure},
MASt3R~\cite{leroy2024grounding}, VGGT~\cite{wang2025vggt}, Depth Anything 3~\cite{lin2025depth}, CUT3R~\cite{wang2025continuous}, and $\pi^3$~\cite{wang2025pi};
(ii) {structure-based localization}, represented by STDLoc~\cite{huang2025sparse}; and
(iii) {3D registration methods}, including GeoTransformer~\cite{qin2023geotransformer} and GaussReg~\cite{chang2024gaussreg}.
These methods rely respectively on reliable 2D correspondences, consistent intermediate representations, or sufficient 3D overlap. However, such assumptions are often violated in aerial-to-ground scenarios due to severe viewpoint, scale, and appearance discrepancies. We omit AerialMegaDepth \cite{vuong2025aerialmegadepth} due to a fundamental task mismatch: it operates on paired images with known co-visibility, while our method handles multiple unpaired images without correspondence priors.
To maximize the performance of existing algorithms, we fine-tune GeoTransformer and GaussReg on synthetic MatrixCity Big-city reconstructions and evaluate them on Small-city and HorizonGS without further adaptation. Other methods use publicly available pretrained weights; GeoBridge requires no task-specific fine-tuning.

\textbf{Quantitative Analysis.}
Tables~\ref{tab:t1} and~\ref{tab:t2} show that GeoBridge achieves consistently lower pose errors and higher recall than the evaluated baselines on both synthetic and real-world datasets. Most existing methods struggle with the large viewpoint and scale gaps between aerial and ground observations. For example, COLMAP produces no valid pose estimates on the evaluated HorizonGS queries (PER = 0\%), while methods such as STDLoc can produce highly inaccurate poses due to erroneous cross-view correspondences. In a few cases, severe pixel mismatches result in extremely large translation errors, leading to abnormally high ATE values.
After synthetic-data fine-tuning, GeoTransformer and GaussReg achieve competitive recall on MatrixCity, but their accuracy decreases on HorizonGS. These results indicate limited transfer in the evaluated synthetic-to-real setting, where scene structure, coverage, and reconstruction characteristics differ.
In contrast, GeoBridge reduces the aerial-ground domain gap by introducing geometry-consistent virtual views, converting cross-view matching into real-to-virtual matching. The retrieved correspondences are further aggregated across multiple observations through the similarity transformation $\mathbf{T}_L^W$, which reduces the influence of individual matching failures. As a result, even when some ground images have limited direct correspondence with the aerial scene due to occlusion, their poses can still be recovered through geometric connectivity within the local SfM reconstruction.

\textbf{Efficiency Comparison.} The last column of Table~\ref{tab:t1} reports the mean per-scene runtime under identical hardware and execution conditions, including inference and all required data preparation but excluding network fine-tuning. For GeoTransformer, we separately reconstruct dense aerial and ground point clouds using COLMAP. For GaussReg, we follow its default settings~\cite{chang2024gaussreg}, optimizing separate aerial and ground 3DGS representations for 10,000 iterations each. GeoBridge likewise requires aerial reconstruction and ground-level virtual-view preparation. Although GeoBridge incurs a longer end-to-end runtime, it achieves substantially higher registration accuracy than both baselines. The additional cost primarily arises from addressing two fundamental challenges. Ground-level virtual-view synthesis and refinement mitigate the extreme aerial--ground viewpoint discrepancy that makes direct matching unreliable. Three-stage image retrieval identifies reliable image associations across large, unpaired image sets, where sparse correspondences and visual ambiguity make correspondence discovery particularly challenging. Together, these stages enable GeoBridge to consistently outperform the evaluated methods on both synthetic and real-world data without task-specific training.

\textbf {Qualitative Analysis.}
Fig.~\ref{fig:visual} visualizes ground-pose accuracy in MatrixCity scenes reconstructed using HorizonGS. GeoBridge consistently yields high-fidelity renderings that closely match the ground truth, though minor misalignments remain detectable at the image peripheries. In contrast, GeoTransformer, the second-best performing baseline, exhibits more pronounced marginal artifacts and occasionally struggles with vertical stability in narrow urban corridors. This lack of road-surface constraints can cause the camera to ``sink'' beneath the terrain, resulting in physically implausible and severely degraded views. These results demonstrate that GeoBridge provides more reliable structural priors for consistent global registration.

\subsection{Ablation Study}

Unless otherwise specified, all ablation results are reported as the average of five independent runs on a $100\,\text{m}\times100\,\text{m}$ region from MatrixCity to ensure statistical reliability.

\textbf{Effect of Retrieval Backbone.}
Table~\ref{tab:ablation3} compares different feature backbones for the ASMK retrieval stage. Although VGGT and Depth Anything 3 achieve strong performance on conventional geometric vision tasks, they are less effective under the severe viewpoint and appearance discrepancies between synthesized and real ground views. In contrast, DINOv2~\cite{oquab2023dinov2} exhibits stronger cross-domain consistency due to its robust self-supervised representation. MASt3R achieves the best overall performance, as its matching-oriented feature design better captures both geometric and structural consistency, resulting in the highest AUC and lowest ATE.

\textbf{Effect of Multi-stage Retrieval.}
Table~\ref{tab:ablation2} analyzes the contribution of each stage in the proposed retrieval pipeline. ASMK serves as an efficient coarse retrieval stage that substantially reduces the search space in large-scale environments. Building upon this initialization, MASt3R-based correspondence verification significantly improves matching quality and leads to a large performance gain in AUC. Finally, the spatial consistency filtering stage removes geometrically inconsistent candidates, further improving registration stability and reducing ATE. Together, these stages form a progressively refined retrieval framework that balances efficiency, robustness, and geometric accuracy.

\subsection{Failure Case} Our method performs robustly across the majority of test cases. However, failure still occurs in extreme scenarios where the ground-level query is largely occluded by an overhead viaduct, leaving only a small portion of distant scene visible from the aerial perspective. Under such conditions, even human observers struggle to establish reliable cross-view correspondence.

\begin{table}[t]
    \centering
    \caption{Ablation study of feature extraction.}
    \label{tab:ablation3}
    \small
    \setlength{\tabcolsep}{3pt}
    \begin{tabular}{l ccc}
    \toprule
    Method & AUC@30$\uparrow$ & ARE($^\circ\!\downarrow$) & ATE($m\!\downarrow$) \\ \midrule
    VGGT                    & 0.371          & 64.355         & 35.753            \\
    Depth Anything 3        & 0.765          & 14.524         & 4.722            \\
    DINOv2                  & 0.943          & \textbf{1.231}         & 1.600            \\
    MASt3R (complete)        & \textbf{0.948}          & 1.302         & \textbf{1.51}            \\
    \bottomrule
    \end{tabular}
\end{table}

\begin{table}[t]
    \centering
    \caption{An ablation study of image retrieval.}
    \label{tab:ablation2}
    \small
    \setlength{\tabcolsep}{3pt}
    \begin{tabular}{ccc|ccc}
        \toprule
        ASMK & MASt3R & Spatial & AUC@30$\uparrow$ & ARE($^\circ\!\downarrow$) & ATE($m\!\downarrow$) \\
        \midrule
        \checkmark & -- & -- & 0.862 & 3.811 & 2.934 \\
        \checkmark & \checkmark & -- & 0.941 & \textbf{0.993} & 1.538 \\
        \checkmark & \checkmark & \checkmark & \textbf{0.948} & 1.302 & \textbf{1.512} \\
        \bottomrule
    \end{tabular}
\end{table}

\section{Conclusion}
\label{sec:conclusion}

We have presented GeoBridge, a framework for large-scale aerial-ground pose estimation that bridges the substantial domain gap via geometry-consistent virtual views. By synthesizing ground-level observations from aerial reconstructions, GeoBridge reformulates cross-view matching into a more tractable same-view registration task. Our hierarchical retrieval and global alignment strategies further ensure robust localization by leveraging multi-view geometric consistency in complex urban environments.
Extensive experiments demonstrate that GeoBridge consistently outperforms existing image-based, structure-based, and 3D registration baselines, particularly under severe viewpoint shifts and occlusions. While the current multi-view synthesis pipeline and matching process introduce computational overhead, we expect future optimizations in generative efficiency to mitigate this limitation. Ablation studies further suggest significant potential as larger cross-view datasets emerge. We hope GeoBridge motivates future research on synthesis-guided geometric reasoning for digital twins, embodied navigation, and urban-scale scene understanding.

\bibliographystyle{IEEEtran}
\bibliography{references}

\end{document}